\PassOptionsToPackage{table}{xcolor}
\documentclass[letterpaper]{article} 
\usepackage{aaai2027}  

\usepackage[hyphens]{url}  
\usepackage{graphicx} 
\usepackage{natbib}
\usepackage{caption}
\usepackage{algorithm}
\usepackage{algorithmic}
\usepackage{amsmath}
\usepackage{amssymb}

\usepackage{newfloat}
\usepackage{listings}
\DeclareCaptionStyle{ruled}{
	labelfont=normalfont,
	labelsep=colon,
	strut=off
}
\floatstyle{ruled}
\newfloat{listing}{tb}{lst}{}
\floatname{listing}{Listing}

\usepackage{booktabs}
\usepackage{xspace}

\newcommand{\rev}[1]{#1}

\definecolor{bestbg}{gray}{0.95}
\newcommand{\best}[1]{\cellcolor{bestbg}\textbf{#1}}

\title{Beyond Achromatic Pixels: Camera-Agnostic Color Constancy via Cross-Camera Color Mapping}
\author{
    Shuwei Li\textsuperscript{\rm 1}\equalcontrib,
    Kun Tan\textsuperscript{\rm 2}\equalcontrib,
    Xin Zhang\textsuperscript{\rm 3},
    Xuanhao Qi\textsuperscript{\rm 4},
    Jianxin Lin\textsuperscript{\rm 2},
    Lei Tan\textsuperscript{\rm 3}\corresponding
}
\affiliations{
    \textsuperscript{\rm 1}Independent Researcher, \textsuperscript{\rm 2}Xiamen University, \textsuperscript{\rm 3}National University of Singapore, \textsuperscript{\rm 4}Xi'an Jiaotong University\\
    shuwei@u.nus.edu (Shuwei Li), lei.tan@nus.edu.sg (Lei Tan)
}

\begin{document}

\maketitle

\begin{abstract}

Learning-based color constancy achieves high accuracy on the cameras seen during training but often generalizes poorly to unseen cameras. To better understand this limitation, we analyze cross-camera color constancy and find that chromatic surface colors are substantially more affected by camera changes, limiting the transferability of learned color-to-illuminant associations across cameras. Motivated by this observation, we propose \textbf{CACM}, a camera-agnostic color constancy framework that generalizes to an unseen test camera without requiring its information. During training, CACM first learns a color space mapping between different cameras and illuminants, and performs large-scale online camera augmentation over publicly available cameras, exposing the estimator to diverse real and virtual camera responses. During inference, CACM progressively refines the illuminant estimate so that subsequent predictions operate on increasingly white-balanced inputs. Extensive experiments on standard cross-camera benchmarks demonstrate strong accuracy and generalization performance.

\end{abstract}

\begin{links}
    \link{Code}{https://github.com/NothingIknow/cacm}
\end{links}


\section{Introduction}
\label{sec:intro}

Computational color constancy (CC), commonly implemented as auto white balance in cameras and raw-processing software, estimates the scene illuminant so that object colors can be recovered under a canonical illumination.
Over the past decades, CC methods have evolved from physics-based~\cite{tominaga1996multichannel,finlayson2001convex,finlayson2001solving,woo2017improving} and statistics-based approaches~\cite{buchsbaum1980spatial,brainard1986analysis,van2007edge,qian2019cvpr,chakrabarti2011color} to learning-based models~\cite{gehler2008bayesian,barron2015convolutional,hu2017fc4,lo2021clcc,afifi2022auto,yu2020cascading,li2024nightcc}, which directly regress the illuminant from raw images and achieve strong accuracy.
However, their performance often drops substantially on unseen cameras.
Raw images are recorded in sensor-specific color spaces determined by camera spectral sensitivities, causing the relationship between observed image colors and the scene illuminant to vary across sensors.
In practical applications, the test camera may be unknown or its calibration metadata may be unavailable, making camera-specific adaptation difficult.

\begin{figure}[t]
  \centering
  \includegraphics[width=\linewidth]{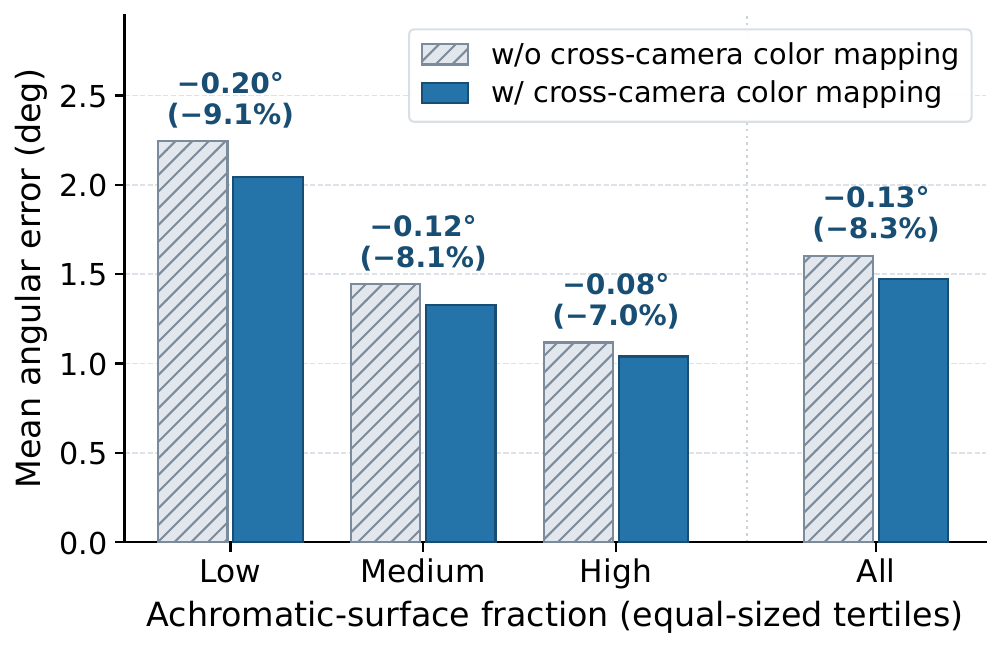}
\caption{Illuminant estimation errors increase on scenes with few achromatic surfaces.
{Stratifying Gehler-Shi test scenes into three equal-sized groups (Low, Medium, and High) by their fraction of near-achromatic pixels, cross-camera error roughly doubles from the High to the Low group.
Our cross-camera color mapping yields consistently larger gains as achromatic cues become scarcer.}}
  \label{fig:neutral}
\end{figure}

Existing approaches address this problem from different perspectives.
Few-shot methods~\cite{mcdonagh2018formulating,hernandez2020multi} adapt the model using a small labeled target-camera set.
DMCC~\cite{yue2024effective} requires a white-point measurement for each camera.
SIIE~\cite{afifi2019sensor} learns a device-independent color representation.
C5~\cite{afifi2021cross} exploits unlabeled target-camera images.
More recently, GCC~\cite{chang2025gcc}, CCMNet~\cite{kim2025ccmnet}, and VLM-CC~\cite{Li_2026_CVPR} remove the need for target-camera images by leveraging generative priors, camera calibration parameters, or vision-language models.
These methods primarily compensate for the discrepancy between cameras through adaptation, calibration, or stronger priors.
Relatively less attention has been paid to understanding how camera spectral sensitivities influence different types of image evidence and how such evidence can be exploited more reliably across unseen cameras.

In this work, we first analyze the image formation process to better understand why learning-based methods transfer poorly across cameras.
We show that different surface colors exhibit different degrees of cross-camera transferability.
For achromatic surfaces, the learned association between pixel values and illuminant color remains largely consistent across different cameras.
However, for chromatic surfaces, the observed color depends on both the surface reflectance and the camera spectral sensitivities.
Consequently, color-to-illuminant associations learned from one camera transfer less reliably to another. Fig.~\ref{fig:neutral} shows that a model trained without cross-camera augmentation nearly doubles its error on scenes where achromatic surfaces are scarce.

At the same time, chromatic surfaces typically occupy a much larger portion of natural scenes than achromatic ones and therefore contain abundant information for illuminant estimation.
Rather than relying primarily on achromatic cues or stronger external priors, our goal is to make these chromatic cues transferable across cameras.
Guided by this analysis, we propose \textbf{CACM}, a \textbf{C}amera-\textbf{A}gnostic color constancy framework via cross-camera \textbf{C}olor \textbf{M}apping.
First, we learn an illuminant-preserving cross-camera color mapping that synthesizes diverse camera responses while preserving the illuminant label.
This enables large-scale camera augmentation, allowing the estimator to learn camera-invariant color-to-illuminant associations from chromatic surfaces.
Second, we progressively refine the illuminant estimate during inference so that each prediction is made from an increasingly white-balanced image, where the influence of camera-dependent chromatic shifts is reduced.

In summary, our main contributions are as follows:

\begin{itemize}

\item We propose \textbf{CACM}, a camera-agnostic color constancy framework that improves the cross-camera transferability of chromatic-surface cues through cross-camera color mapping, without the need for any target-camera information.

\item We provide an analysis of cross-camera color constancy from the image formation model, revealing how camera spectral sensitivities affect the transferability of color-to-illuminant associations and motivating the design of our training and inference strategies.

\item Extensive experiments on multiple cross-camera benchmarks demonstrate strong generalization performance. 
\end{itemize}

\section{Related Work}
\label{sec:related}
Computational color constancy, commonly termed Auto White Balance (AWB) in digital photography, keeps object colors consistent under varying illumination~\cite{barnard1995computational}. AWB estimates the scene light color and applies a linear correction to the camera-specific raw image so that the result appears as if captured under neutral white light. It is a core module of the camera ISP pipeline and is closely related to broader low-level vision restoration tasks~\cite{jin2022unsupervised,jin2023enhancing,xiao2026uhd,xiao2026event}.

Statistical methods~\cite{land1977retinex,finlayson2004shades,van2007edge,gijsenij2011improving,cheng2014illuminant,qian2018revisiting,qian2019cvpr,land1971lightness,chakrabarti2011color,brainard1986analysis,barnard2002comparison,gao2014efficient,akbarinia2017colour} estimate the illuminant from assumptions about scene color distributions or spatial statistics, as in Gray-World~\cite{buchsbaum1980spatial}, White-Patch~\cite{land1977retinex}, and Shades-of-Gray~\cite{finlayson2004shades}. They are simple and efficient, but their assumptions break in complex or unbalanced scenes, which limits their accuracy.

\begin{figure*}[t]
  \centering
 	 \includegraphics[width=\linewidth]{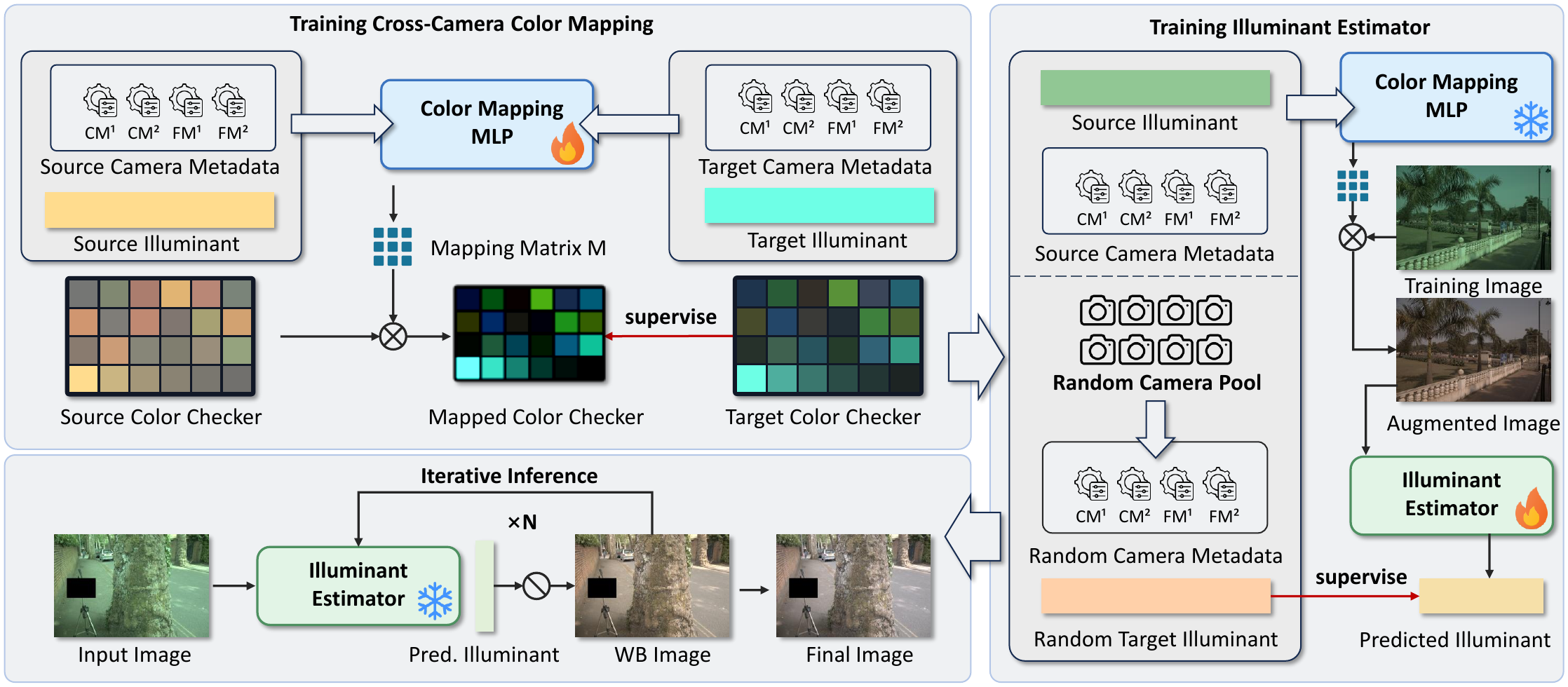}
\caption{
Overview of the proposed CACM framework.
The cross-camera color mapping is first trained from paired ColorChecker observations. Given the metadata and illuminants of a source and target camera, a lightweight MLP predicts a mapping matrix that transforms the source patches toward their target-camera responses. The learned mapping is then frozen and used to train the illuminant estimator. For each training image, a target camera is sampled from a large camera pool together with a random target illuminant, producing an augmented image with a corresponding supervision label. At inference time, the trained estimator is applied iteratively: each predicted illuminant is used to white-balance the original input, and the refined image is fed back to the estimator for a fixed number of iterations.
}
  \label{fig:overview}
\end{figure*}

Learning-based methods~\cite{gehler2008bayesian, gijsenij2010color, bianco2015color, shi2016deep, oh2017approaching, qian2017recurrent, yu2020cascading, barron2015convolutional, barron2017fast, hu2017fc4, xu2020end, lo2021clcc, yue2023color, li2024nightcc, tang2022transfer,Rizzo_2023,das2021generativemodelsmultiilluminationcolor, chakrabarti2015color, bianco2019quasi, sidorov2019conditional, li2023mimtmultiilluminantcolorconstancy} regress the illuminant directly from raw images and substantially improve accuracy. However, they remain tightly coupled to the training camera's imaging pipeline and degrade on a different sensor, so a new camera typically requires newly collected data.

Cross-camera color constancy addresses this limitation. Meta-AWB~\cite{mcdonagh2018formulating} and the multi-hypothesis approach~\cite{hernandez2020multi} adapt using a few labeled target-camera samples, DMCC~\cite{yue2024effective} needs a single D65 white-point measurement per sensor, and sensor-to-sensor transfer~\cite{koskinen122020cross} remaps training data to the target response; all require some knowledge of the target camera.
Building on convolutional color constancy~\cite{barron2015convolutional}, SIIE~\cite{afifi2019sensor} maps raw images into a device-independent working space, while C5~\cite{afifi2021cross} exploits unlabeled target-camera RAW images through a hypernetwork.
More recently, GCC~\cite{chang2025gcc} synthesizes virtual ColorChecker observations as illumination references, CCMNet~\cite{kim2025ccmnet} leverages camera characterization matrices, and VLM-CC~\cite{Li_2026_CVPR} iteratively refines estimates with vision-language feedback, though it still relies on target-camera metadata for pseudo-sRGB rendering.

Unlike these methods, which improve generalization through adaptation, calibration, or stronger priors, we revisit the problem from the perspective of image formation: we analyze how camera spectral sensitivities affect the transferability of chromatic-surface cues, and propose cross-camera color mapping to make them transferable without requiring any target-camera information.

\section{Problem Formulation and Analysis}
\label{sec:analysis}

We assume a single global illuminant.
A pixel's raw response in camera $c$ is
\begin{equation}
\rho_c(x)=\int E(\lambda)S_x(\lambda)R_c(\lambda)d\lambda,
\label{eq:spectral}
\end{equation}
where $E$ is the illuminant spectrum, $S_x$ the surface reflectance at location $x$, and $R_c$ denotes the camera spectral sensitivities.

Under the standard diagonal model, the observed image ${I}\in\mathbb{R}^{H\times W\times3}$ is expressed as the element-wise product of a white-balanced image $\hat{I}$ and the illuminant,
\begin{equation}
I=\hat{I}\odot\boldsymbol{\ell}_c,
\qquad
\boldsymbol{\ell}_c=\int E(\lambda)R_c(\lambda)d\lambda,
\label{eq:formation}
\end{equation}
where $\hat{I}$ denotes the image as it would appear under a neutral white illuminant and $\boldsymbol{\ell}_c$ is the illuminant represented in the color space of camera $c$.
The goal of computational color constancy is to estimate $\hat{\boldsymbol{\ell}}=f(I)$.
Our objective is to achieve robust generalization to unseen cameras without requiring camera-specific calibration or adaptation.

To analyze cross-camera color constancy, we consider the image formation model in log-chromaticity space.
Let
\[
\mathbf{y}=
\left(
\log\frac{\rho^r}{\rho^g},
\log\frac{\rho^b}{\rho^g}
\right),
\]
then Eq.~(\ref{eq:formation}) can be written as
\begin{equation}
\mathbf{y}
=
\boldsymbol{\theta}
+
\mathbf{m}(S,R_c)
+
\boldsymbol{\varepsilon},
\label{eq:decomp}
\end{equation}
where $\boldsymbol{\theta}$ denotes the illuminant log-chromaticity,
$\mathbf{m}(S,R_c)$ captures the combined effect of the surface reflectance and the camera spectral sensitivities, and
$\boldsymbol{\varepsilon}$ represents image noise.

Changing the camera modifies the surface-dependent term
\[
\Delta\mathbf m
=
\mathbf m(S,R_{c'})
-
\mathbf m(S,R_c),
\]
thereby changing the observed chromaticity.
Since this variation depends on the surface reflectance, different surface colors exhibit different degrees of cross-camera transferability.

The implications of Eq.~(\ref{eq:decomp}) can be understood through two representative cases.
For spectrally flat (achromatic) surfaces,
$\mathbf{m}=\mathbf{0}$ regardless of the camera,
so the observed chromaticity directly reflects the illuminant and is naturally transferable across cameras.
In contrast, for chromatic surfaces,
$\mathbf{m}$ depends jointly on the surface reflectance and the camera spectral sensitivities.
Consequently, although chromatic surfaces contain rich information for illuminant estimation, the corresponding color-to-illuminant associations become camera dependent and transfer less reliably across cameras.

This observation motivates the proposed framework.
During training, cross-camera color mapping exposes the estimator to a broad distribution of camera responses, encouraging it to learn more transferable chromatic-surface cues.
During inference, we further adopt iterative refinement to progressively refine the illuminant estimate.
\section{Proposed Method}
\label{sec:method}

As shown in Fig.~\ref{fig:overview}, our framework consists of three components. We first learn a full color mapping that transforms a raw image into the response of arbitrary target cameras while preserving the ground-truth illuminant. We then train an illuminant estimator with the mapping applied online, exposing each training image to diverse camera responses and improving cross-camera generalization. Finally, we perform iterative inference, progressively removing the residual color cast so that each subsequent estimate is made from a better white-balanced image.

\subsection{Cross-Camera Color Mapping}
\label{sec:mapping}

Training a camera-robust illuminant estimator requires exposing the estimator to a wide range of camera responses under diverse illuminants.
Since the response change between two cameras generally mixes all three color channels, a commonly used diagonal transform is insufficient.
We therefore learn a cross-camera color mapping that synthesizes the response of arbitrary target cameras while preserving the target illuminant.
Because the mapping is parameterized only by publicly available camera characterization metadata, it can be applied to hundreds of real cameras collected from public DNG profiles, enabling large-scale online camera augmentation beyond existing datasets.

We model the mapping from camera $a$ to camera $b$ in a second-order root-polynomial space following~\cite{finlayson2015root}.
A pixel $\rho=(r,g,b)^\top$ is lifted to
$\phi(\rho)=(r,\,g,\,b,\,\sqrt{rg},\,\sqrt{rb},\,\sqrt{gb})^\top$,
whose entries are homogeneous of degree one and therefore {equivariant} to exposure.
The mapped response is then given by
\[
\rho_b=\mathbf{M}^\top\phi(\rho_a),
\]
where $\mathbf{M}\in\mathbb{R}^{6\times3}$.

An illuminant vector carries both brightness and chromaticity, and illuminant estimation only requires preserving the target chromaticity.
Preserving target chromaticity can be done with a soft loss penalty or directly through the matrix structure.
We choose the structural route so the constraint holds by construction.
Under illuminant $\boldsymbol{\ell}_a$, an achromatic surface of brightness $k>0$ has response $k\boldsymbol{\ell}_a$, which lifts to $k\phi_1$ with $\phi_1=\phi(\boldsymbol{\ell}_a)$.
Rather than letting the network predict all 18 entries of $\mathbf{M}$ freely, we factor out this neutral-axis constraint to reduce the learning burden.
We parameterize $\mathbf{M}$ as a fixed base term plus a projected residual:
\begin{equation}
\mathbf{M}=\mathbf{M}_0+\mathbf{P}\mathbf{W},
\qquad
\mathbf{P}=\mathbf{I}_6-\frac{\phi_1\phi_1^\top}{\|\phi_1\|^2},
\label{eq:constraint}
\end{equation}
where $\mathbf{M}_0=[\,\mathrm{diag}(r_b/r_a,\,g_b/g_a,\,b_b/b_a);\,\mathbf{0}_{3\times3}\,]$ satisfies $\mathbf{M}_0^\top\phi_1=\boldsymbol{\ell}_b$ and $\mathbf{P}$ projects onto the orthogonal complement of $\phi_1$.
Because $\mathbf{P}\phi_1=\mathbf{0}$ and $\phi$ is homogeneous of degree one, $\mathbf{M}^\top\phi(k\boldsymbol{\ell}_a)=k\,\boldsymbol{\ell}_b$ holds for every $\mathbf{W}$ and any $k>0$.
This keeps the target chromaticity exact across all brightness levels and at every training step.
It locks 3 of the 18 degrees of freedom in $\mathbf{M}$ and leaves the remaining 15 degrees of freedom in $\mathbf{W}$ to model chromatic changes across cameras.

Instead of calibrating a separate mapping for every camera pair, we predict $\mathbf{W}$ from camera metadata and illuminant colors.
Each camera $c$ provides two color matrices and two forward matrices,
\[
\mathcal{C}_c=
\{\mathbf{CM}_c^{1},\mathbf{CM}_c^{2},
\mathbf{FM}_c^{1},\mathbf{FM}_c^{2}\},
\]
calibrated under two standard illuminants in raw image profiles.
These matrices encode the camera-specific color formation process and provide cues for inferring cross-camera color shifts.
A lightweight network $g$ predicts the residual as
\begin{equation}
\mathbf{W}
=
g(\mathcal{C}_a,\,
\mathcal{C}_b,\,
\boldsymbol{\ell}_a,\,
\boldsymbol{\ell}_b).
\label{eq:predictor}
\end{equation}
Restricting $\mathbf{W}$ to this 15-dimensional subspace narrows the prediction target and lowers fitting difficulty.

We train $g$ using ColorChecker observations extracted from existing raw color constancy datasets.
Because every ColorChecker contains the same 24 reference patches, any pair of images from different cameras gives paired observations
$\{(\rho_k^a,\rho_k^b)\}_{k=1}^{24}$
of identical surface colors along with their ground-truth illuminants $\boldsymbol{\ell}_a$ and $\boldsymbol{\ell}_b$.
We supervise $g$ using the reconstruction error between the mapped source patches $\mathbf{M}^\top\phi(\rho_k^a)$ and the target patches $\rho_k^b$.
Because $\mathbf{M}$ is affine in $\mathbf{W}$, each pair also admits a closed-form least-squares fit for $\mathbf{W}$.

\subsection{Training Illuminant Estimator}
\label{sec:estimator}

With the cross-camera color mapping model in place, we train the illuminant estimator with random camera augmentation.
For every training image, we sample a target camera and a target illuminant, re-render the image through the predicted mapping, and supervise the estimator with $\boldsymbol{\ell}_b$.
Following the effectiveness of pretrained backbones demonstrated by VLM-CC, we adopt a simple architecture consisting of a pretrained vision backbone and a lightweight prediction head.
The network outputs a normalized illuminant estimate and is optimized using the standard angular error loss.

Target cameras are sampled from a pool of {804} real cameras.
We collect their color and forward matrices from publicly available Adobe DNG profiles, removing incomplete entries, duplicate calibrations, non-photographic sensors, and all cameras appearing in the evaluation datasets.
By sampling target cameras independently for every training image and every epoch, the estimator is exposed to a diverse distribution of camera responses instead of learning camera-specific color associations.

To further increase camera diversity, we perturb the predicted residual $\mathbf{W}$ with zero-mean Gaussian noise proportional to its magnitude.
Since the perturbation enters through the same projection $\mathbf{P}$ in Eq.~(\ref{eq:constraint}), each sampled mapping remains illuminant preserving while representing a nearby camera response.
This extends the finite set of real cameras into a continuous distribution of camera responses.
Target illuminants are sampled on a cone around the neutral axis, with small cast angles sampled more frequently than large ones.

\subsection{Iterative Inference}
\label{sec:inference}

Motivated by the analysis above, we further adopt iterative refinement during inference.
Rather than estimating the illuminant in a single step, the estimator progressively updates the illuminant estimate by repeatedly correcting the residual color cast.

Starting from the input image $I^{(0)}=I$ and an initial neutral illuminant estimate $\hat{\boldsymbol{\ell}}^{(0)}$, the estimator predicts a residual correction
$\mathbf{p}^{(t)}=f(I^{(t-1)})$
at iteration $t$.
Note that $f$ always predicts the illuminant of its input image; when the input is already partially white-balanced, this prediction corresponds to the remaining residual cast, so the same network is used without modification at every iteration.
The illuminant estimate is updated as
\begin{equation}
\hat{\boldsymbol{\ell}}^{(t)}
=
\mathcal{N}
\left(
\hat{\boldsymbol{\ell}}^{(t-1)}
\odot
\mathbf{p}^{(t)}
\right),
\end{equation}
and the original raw image is white-balanced using the updated estimate,
\begin{equation}
I^{(t)}
=
I^{(0)}
\oslash
\hat{\boldsymbol{\ell}}^{(t)},
\label{eq:refine}
\end{equation}
where $\odot$ and $\oslash$ denote channel-wise multiplication and division, and $\mathcal{N}$ normalizes the illuminant estimate.
Each intermediate image is rescaled by its maximum intensity before the next forward pass.
We perform a fixed $T=3$ iterations and use $\hat{\boldsymbol{\ell}}^{(T)}$ as the final prediction.

The refinement is applied only during inference and requires no unrolled training.
Each iteration predicts only the remaining residual color cast, progressively improving the illuminant estimate.

\section{Experiments}
\begin{figure}[t]
  \centering
  \includegraphics[width=\linewidth]{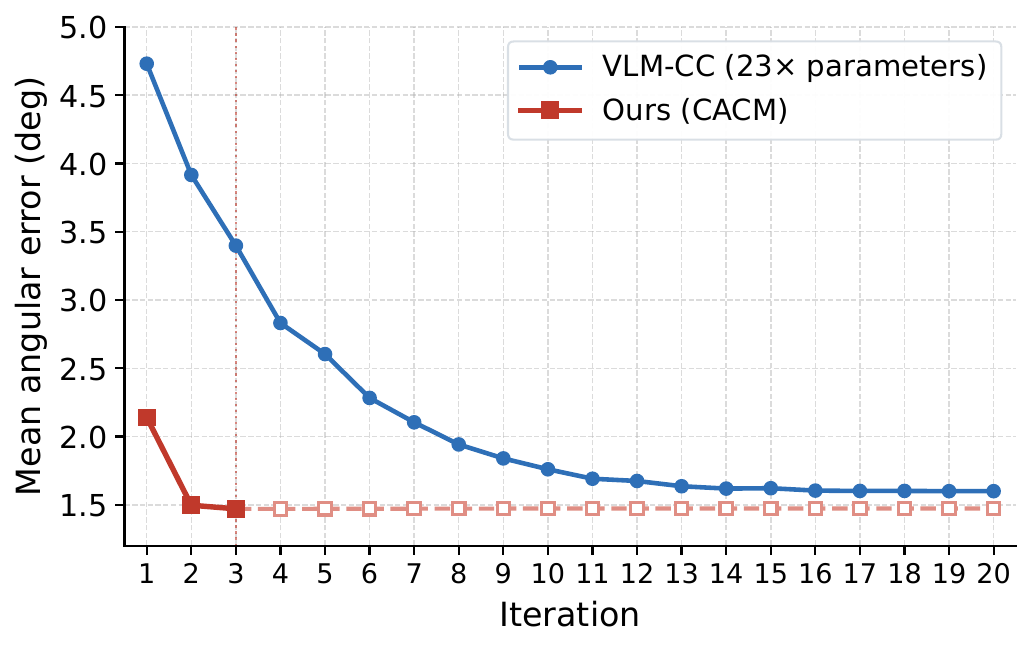}
  \caption{Convergence of iterative refinement on Gehler-Shi (leave-one-out).
  Our estimator converges within three iterations to \rev{$1.47^\circ$ (and remains stable at $1.47^\circ$ through $T{=}20$ measured iterations)}, whereas VLM-CC \rev{(7B)} requires roughly twenty iterations to reach
  $1.60^\circ$ while using $23\times$ more parameters.}
  \label{fig:iteration_convergence}
\end{figure}

\begin{table}[t]
	\centering
	\small
	\setlength{\tabcolsep}{3pt}
	\begin{tabular}{l|ccccc}
		\toprule
		\multicolumn{6}{c}{{\textbf{Train:} Cube+, NUS-8, Intel-TAU $\rightarrow$ \textbf{Test:} Gehler-Shi}} \\
		\hline
		Method & Mean & Med. & Tri. & B.25\% & W.25\% \\
		\hline
		2nd-order Gray-Edge    & 5.13 & 4.44 & 4.62 & 2.11 & 9.26 \\
		Shades-of-Gray & 4.93 & 4.01 & 4.23 & 1.14 & 10.20 \\
		Gray-World    & 4.74 & 3.60 & 3.91 & 0.97 & 10.44 \\
		PCA-based B/W Colors & 3.52 & 2.14 & 2.47 & 0.50 & 8.74 \\
		ASM            & 3.80 & 2.40 & 2.70 & -    & -    \\
		Woo \emph{et al.} & 4.30 & 2.86 & 3.31 & 0.71 & 10.14 \\
		Grayness Index        & 3.07 & 1.87 & 2.16 & 0.43 & 7.62 \\
		Cross-dataset CC & 2.87 & 2.21 & -  & -    & -    \\
		Quasi-U            & 3.46 & 2.23 & -    & -    & -    \\
		SIIE               & 2.77 & 1.93 & -    & 0.55 & 6.53 \\
		FFCC                & 2.95 & 2.19 & 2.35 & 0.57 & 6.75 \\
		C5 ($m=7$)          & 2.36 & 1.61 & 1.74 & 0.44 & 5.60 \\
		C5 ($m=9$)          & 2.50 & 1.99 & 2.03 & 0.53 & 5.46 \\
		CCMNet               & 2.23 & 1.53 & 1.62 & \best{\rev{0.36}} & 5.46 \\
		VLM-CC\rev{\textsuperscript{\dag}} & \underline{\rev{1.60}} & \underline{\rev{1.21}} & \underline{\rev{1.27}} & \rev{0.44} & \underline{\rev{3.44}} \\
		\hline
		\textbf{Ours} & \best{\rev{1.47}} & \best{\rev{1.14}} & \best{\rev{1.18}} & \underline{\rev{0.40}} & \best{\rev{3.15}} \\
		\bottomrule
	\end{tabular}
	\caption{Leave-one-out evaluation on the Gehler-Shi dataset.}
	\label{tab:gehler}
\end{table}

\begin{table}[t]
	\centering
	\small
	\setlength{\tabcolsep}{3pt}
	\begin{tabular}{l|ccccc}
		\toprule
		\multicolumn{6}{c}{{\textbf{Train:} Gehler-Shi, NUS-8, Intel-TAU $\rightarrow$ \textbf{Test:} Cube+}} \\
		\hline
		Method & Mean & Med. & Tri. & B.25\% & W.25\% \\
		\hline
		Gray-world    & 3.52 & 2.55 & 2.82 & 0.60 & 7.98 \\
		1st-order Gray-Edge    & 3.06 & 2.05 & 2.32 & 0.55 & 7.22 \\
		2nd-order Gray-Edge    & 3.28 & 2.34 & 2.58 & 0.66 & 7.44 \\
		Shades-of-Gray & 3.22 & 2.12 & 2.44 & 0.43 & 7.77 \\
		Cross-dataset CC & 2.47 & 1.94 & -  & -    & -    \\
		Quasi-U            & 2.69 & 1.76 & 2.00 & 0.49 & 6.45 \\
		SIIE               & 2.14 & 1.44 & -    & 0.44 & 5.06 \\
		FFCC                & 2.69 & 1.89 & 2.08 & 0.46 & 6.31 \\
		DMCC              & 2.23 & 1.63 & 1.78 & 0.49 & 4.95 \\
		C5 ($m=7$)          & 1.87 & 1.27 & 1.40 & \underline{0.41} & 4.36 \\
		C5 ($m=9$)          & 1.92 & 1.32 & 1.46 & 0.44 & 4.44 \\
		CCMNet               & 1.68 & \best{\rev{1.16}} & \underline{1.26} & \best{\rev{0.38}} & 3.89 \\
		VLM-CC\rev{\textsuperscript{\dag}} & \underline{\rev{1.64}} & \rev{1.32} & \rev{1.37} & \rev{0.46} & \underline{\rev{3.39}} \\
		\hline
		\textbf{Ours}  & \best{\rev{1.53}} & \underline{\rev{1.19}} & \best{\rev{1.25}} & \rev{0.44} & \best{\rev{3.22}} \\
		\bottomrule
	\end{tabular}
	\caption{Leave-one-out evaluation on the Cube+ dataset.}
	\label{tab:cube}
\end{table}

\begin{table}[t]
	\centering
	\small
	\setlength{\tabcolsep}{3pt}
	\begin{tabular}{l|ccccc}
		\toprule
		\multicolumn{6}{c}{{\textbf{Train:} NUS-8 $\rightarrow$ \textbf{Test:} Gehler-Shi}} \\
		\hline
		
		Method & Mean & Med. & Tri. & B.25\% & W.25\% \\
		\midrule
		GI              & 3.07 & 1.87 & 2.16 & \best{0.43} & 7.62 \\
		SqueezeNet-FC4  & 3.02 & 2.36 & 2.50 & 0.81 & 6.36 \\
		C$^4$           & 2.73 & 2.20 & 2.28 & 0.72 & 5.69 \\
		SIIE            & 3.72 & 2.46 & 2.79 & 1.02 & 8.51 \\
		CLCC            & 3.62 & 2.57 & 2.51 & 0.89 & 6.30 \\
		C5              & 3.34 & 2.57 & 2.68 & 0.78 & 7.39 \\
		GCC             & 2.35 & 2.02 & 2.06 & 0.78 & 4.57 \\
		CCMNet          & 2.38 & \best{\rev{1.74}} & \best{\rev{1.88}} & \underline{0.46} & 5.62 \\
		VLM-CC\rev{\textsuperscript{\dag}} & \underline{\rev{2.18}} & \underline{\rev{1.86}} & \underline{\rev{1.91}} & \rev{0.62} & \underline{\rev{4.32}} \\
		\hline
		\textbf{Ours}  & \best{\rev{2.14}} & \rev{1.89} & \rev{1.92} & \rev{0.68} & \best{\rev{4.04}} \\
		\bottomrule
	\end{tabular}
	\caption{Cross-camera evaluation from NUS-8 to Gehler-Shi. All results are in degrees.}
	\label{tab:nus-gehler}
\end{table}

\begin{table}[t]
	\centering
	\small
	\setlength{\tabcolsep}{3pt}
	\begin{tabular}{l|ccccc}
		\toprule
		\multicolumn{6}{c}{{\textbf{Train:} Gehler-Shi $\rightarrow$ \textbf{Test:} Gehler-Shi}} \\
		\hline
		{Method} & {Mean} & {Med.} & {Tri.} & {B.25\%} & {W.25\%} \\
		\midrule
		White Patch          & 7.55 & 5.68 & 6.35 & 1.45 & 16.12 \\
		Shades-of-Gray   & 4.93 & 4.01 & 4.23 & 1.14 & 10.20 \\
		PCA-based B/W Colors     & 3.52 & 2.14 & 2.47 & 0.50 & 8.74 \\
		CNN                  & 2.36 & 1.95 & --   & --   & --   \\
		MIMT & 2.27 & 1.76 & 2.01 & 0.52 & 5.95 \\
		FFCC-2 channels       & 1.61 & \best{\rev{0.86}} & 1.02 & \best{0.23} & 4.27 \\
		SqueezeNet-FC4             & 1.65 & 1.18 & 1.27 & 0.38 & 3.78 \\
		IGTN (full)                & 1.58 & 0.92 & --   & 0.28 & 3.70 \\
		C4                         & \best{\rev{1.35}} & \underline{0.88} & \best{\rev{0.99}} & 0.28 & \best{\rev{3.21}} \\
		CLCC                      & 1.44 & 0.92 & 1.04 & \underline{0.27} & 3.48 \\
		GCC                     & 1.91 & 1.80 & 1.84 & 0.60 & 3.46 \\
		VLM-CC\rev{\textsuperscript{\dag}}         & {1.45} & {1.02} & \rev{1.08} & \rev{0.31} & \rev{3.40} \\
		\hline
		\textbf{Ours} & \underline{\rev{1.38}} & \rev{0.91} & \underline{\rev{1.01}} & \rev{0.30} & \underline{\rev{3.26}}   \\
		\bottomrule
	\end{tabular}
	\caption{Three-fold cross-validation on the Gehler-Shi dataset.}
	\label{tab:gehler-threefold}
\end{table}

\subsection{Implementation Details}
The estimator is a DINOv3-pretrained ViT-L~\cite{dinov3} backbone with a linear regression head, fine-tuned end-to-end with AdamW~\cite{adamw} ({3-epoch linear warmup followed by cosine annealing from $1{\times}10^{-5}$ to $1{\times}10^{-6}$}, weight decay $1{\times}10^{-4}$) under the angular error loss, for {60 epochs (batch size 32) cross-dataset and 120 epochs (batch size 8) in-dataset, evaluated at the final epoch}.
Inputs are linear camera RGB resized to \rev{$224{\times}224$} and normalized with ImageNet statistics.
The color mapping network is a two-hidden-layer MLP (128 and 64 units, ${\sim}21$K parameters), trained once on color-checker correspondences from the eight NUS-8 cameras {for cross-dataset experiments (and from each fold's training split for three-fold evaluation)} and frozen {at its final epoch} thereafter.
Target cameras are drawn uniformly from {804} Adobe Standard DNG profiles, obtained after removing duplicate calibrations, unsuitable sensors, and every camera in the evaluation datasets.
Each training sample is mapped to a stochastically perturbed virtual sensor ($\alpha{=}0.01$) and relighted with a cast angle drawn from $[0^\circ,18^\circ]$.
At test time we run $T{=}3$ refinement iterations from a neutral initial estimate with no stopping criterion.

\subsection{Datasets and Evaluation Protocol}
We follow the cross-camera evaluation setup of recent work~\cite{afifi2021cross,kim2025ccmnet,afifi2019sensor,Li_2026_CVPR} on four public RAW datasets: Gehler-Shi~\cite{gehler2008bayesian,hemrit2018rehabilitating} (568 images, Canon 1D and 5D), NUS-8~\cite{cheng2014illuminant} (1{,}736 images, eight cameras), Intel-TAU~\cite{inteltau} (\rev{7{,}022 images across three cameras, of which 4{,}902 images from the two cameras with DNG forward matrices (Canon 5DSR and Nikon D810) are used in training}), and Cube+~\cite{banic2017cubeplus} (1{,}707 images, Canon 550D).
The color mapping MLP is supervised by color-checker observations from NUS-8, so we exclude NUS-8 from evaluation; color-checker regions are masked whenever the illuminant estimator is trained.
Unless stated otherwise we adopt the leave-one-out cross-dataset protocol, training on the remaining datasets and testing on the held-out one, so no camera is shared between training and test.
We additionally report NUS-8$\rightarrow$Gehler-Shi transfer, which uses substantially less training data, and three-fold cross-validation on Gehler-Shi.
Metrics are the mean, median, trimean, Best-25\%, and Worst-25\% angular error between the estimated and ground-truth illuminants.
\subsection{Compared Methods}
We compare against three groups of methods.
\textbf{Statistical methods:} Gray-World~\cite{buchsbaum1980spatial}, White-Patch~\cite{land1977retinex}, Shades-of-Gray~\cite{finlayson2004shades}, 1st- and 2nd-order Gray-Edge~\cite{van2007edge}, PCA-based Bright-and-Dark Colors~\cite{cheng2014illuminant}, ASM~\cite{akbarinia2017colour}, Woo \emph{et al.}~\cite{woo2017improving}, and Grayness Index (GI)~\cite{qian2019cvpr}.
\textbf{Learning-based methods for single camera:} CNN~\cite{bianco2015color}, Quasi-Unsupervised (Quasi-U)~\cite{bianco2019quasi}, FFCC and its two-channel variant~\cite{barron2017fast}, SqueezeNet-FC4~\cite{hu2017fc4}, C$^4$~\cite{yu2020cascading}, IGTN~\cite{xu2020end}, CLCC~\cite{lo2021clcc}, and MIMT~\cite{li2023mimtmultiilluminantcolorconstancy}.
\textbf{Cross-camera methods:} Cross-dataset CC~\cite{koskinen122020cross}, SIIE~\cite{afifi2019sensor}, C5 with $m$ input images~\cite{afifi2021cross}, DMCC~\cite{yue2024effective}, GCC~\cite{chang2025gcc}, CCMNet~\cite{kim2025ccmnet}, and VLM-CC~\cite{Li_2026_CVPR}. {For a fair comparison at the same $224{\times}224$ input resolution, VLM-CC\textsuperscript{\dag} in Tables~\ref{tab:gehler}--\ref{tab:gehler-threefold} is reproduced by us using the official implementation with InternVL3.5-1B trained and evaluated at $224{\times}224$.}

\subsection{Results}
{Our method achieves the lowest Mean and Worst-25\% angular errors across all three cross-camera benchmarks (Tables~\ref{tab:gehler}--\ref{tab:nus-gehler}) without target-camera information, consistently outperforming VLM-CC at matched resolution. In particular, the strong gains on Worst-25\% error indicate that CACM handles challenging scenes where prior cross-camera estimators struggle. On Gehler-Shi leave-one-out (Table~\ref{tab:gehler}), CACM leads across all metrics with low variance ($1.49^\circ{\pm}0.04^\circ$ across three seeds), and it also achieves the best Mean and Worst-25\% accuracy on Cube+ (Table~\ref{tab:cube}) and NUS-8$\rightarrow$Gehler-Shi transfer (Table~\ref{tab:nus-gehler}), while remaining competitive with specialized single-camera estimators under three-fold cross-validation (Table~\ref{tab:gehler-threefold}).}

Importantly, most existing methods require additional information from the test camera. For example, C5 requires image samples from the test camera, while CCMNet and VLM-CC rely on test-camera metadata. Such information may be unavailable in practice, limiting their applicability.
In contrast, our method requires no information from the test camera.
Furthermore, our method uses {less than one-third the parameters of the 1B VLM-CC baseline (and 4.3\% of its 7B variant)} while {consistently outperforming it across all evaluated benchmarks}, demonstrating the efficiency of our framework.
Moreover, as shown in Fig.~\ref{fig:iteration_convergence}, our method requires only three refinement iterations, whereas VLM-CC requires up to 20 iterations.
Together, these advantages make our method more practical.

\subsection{Ablation Study}

\begin{figure}[t]
  \centering
  \includegraphics[width=\columnwidth]{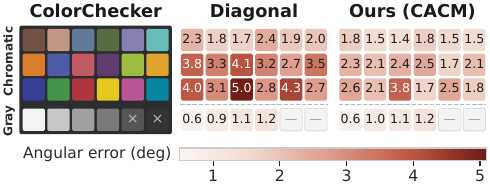}
  \caption{{Cross-camera color mapping accuracy on unseen cameras. Leave-one-camera-out ColorChecker patch angular errors averaged across all eight NUS-8 sensors (excluding two dark patches). While both diagonal relighting and our mapping achieve low errors on achromatic gray patches, our predicted mapping substantially lowers reconstruction error across every chromatic patch, reducing mean error by 31.8\% on chromatic patches.}}
  \label{fig:mapping_cc}
\end{figure}

\begin{table}[t]
  \centering
  \small
  \setlength{\tabcolsep}{3pt}
  \begin{tabular}{l|ccccc}
      \toprule
      \multicolumn{6}{c}{\textbf{Train:} Cube+, NUS-8, Intel-TAU $\rightarrow$ \textbf{Test:} Gehler-Shi} \\
      \hline
      Method & Mean & Med. & Tri. & B.25\% & W.25\% \\
      \hline
      \multicolumn{6}{c}{{(a) Camera Augmentation}} \\
      \hline
      diagonal relighting           & \rev{1.60} & \rev{1.24} & \rev{1.33} & \rev{0.47} & \rev{3.32} \\
      cross-camera mapping  & \best{\rev{1.47}} & \best{\rev{1.14}} & \best{\rev{1.18}} & \best{\rev{0.40}} & \best{\rev{3.15}} \\
      \hline

      \multicolumn{6}{c}{{(b) Perturbation Scale $\alpha$}} \\
      \hline
      $\alpha = 0$   & \rev{1.54} & \rev{1.19} & \rev{1.27} & \rev{0.44} & \rev{3.22} \\
      $\alpha = 0.01$        & \best{\rev{1.47}} & \best{\rev{1.14}} & \best{\rev{1.18}} & \best{\rev{0.40}} & \best{\rev{3.15}} \\
      $\alpha = 0.02$               & \rev{1.49} & \rev{1.16} & \rev{1.22} & \best{\rev{0.40}} & \rev{3.16} \\
      \hline

      \multicolumn{6}{c}{{(c) Target Camera Pool}} \\
      \hline
      test camera      & \rev{1.51} & \rev{1.16} & \rev{1.23} & \rev{0.41} & \rev{3.19} \\
      Adobe camera pool & \best{\rev{1.47}} & \best{\rev{1.14}} & \best{\rev{1.18}} & \best{\rev{0.40}} & \best{\rev{3.15}} \\
      \hline

      \multicolumn{6}{c}{{(d) Illuminant Estimator Backbone}} \\
      \hline
      DINOv3 ConvNeXt-L                       & \rev{1.56} & \best{\rev{1.13}} & \rev{1.26} & \best{\rev{0.38}} & \rev{3.46} \\
      DINOv3 ViT-S  & \rev{2.12} & \rev{1.50} & \rev{1.61} & \rev{0.48} & \rev{4.94} \\
      DINOv3 ViT-L                     & \best{\rev{1.47}} & \rev{1.14} & \best{\rev{1.18}} & \rev{0.40} & \best{\rev{3.15}} \\
      \hline

      \multicolumn{6}{c}{{(e) Inference Stage Iterations}} \\
      \hline
      $T=1$             & \rev{2.14} & \rev{1.55} & \rev{1.71} & \rev{0.54} & \rev{4.70} \\
      $T=2$                & \rev{1.50} & \rev{1.16} & \rev{1.21} & \rev{0.43} & \rev{3.16} \\
      $T=3$          & \best{\rev{1.47}} & \rev{1.14} & \best{\rev{1.18}} & \best{\rev{0.40}} & \best{\rev{3.15}} \\
      $T=4$                & \best{\rev{1.47}} & \best{\rev{1.13}} & \best{\rev{1.18}} & \best{\rev{0.40}} & \best{\rev{3.15}} \\
      \hline

      \multicolumn{6}{c}{\rev{(f) Input Resolution}} \\
      \hline
      \rev{$224{\times}224$} & \best{\rev{1.47}} & \best{\rev{1.14}} & \best{\rev{1.18}} & \best{\rev{0.40}} & \rev{3.15} \\
      \rev{$448{\times}448$} & \rev{1.49}  & \rev{1.18}  & \rev{1.24}  & \rev{0.41}  & \best{\rev{3.09}}  \\
      \bottomrule
    \end{tabular}
  \caption{Comprehensive ablation study in leave-one-out evaluation on Gehler-Shi dataset.}
  \label{tab:ablation-all}
\end{table}

\vspace{0.4em}
\noindent\textbf{Cross-Camera Color Mapping}
Table~\ref{tab:ablation-all}(a) isolates the effect of the cross-camera mapping.
Both settings apply the same illuminant augmentation using a sampled target illuminant, differing in whether the target camera response is synthesized.
A per-channel diagonal transform scales each channel independently without mixing channels, leaving cross-camera spectral differences unmodeled.
By contrast, our mapping synthesizes target-camera responses across channels and reduces every angular error metric.
As shown in Fig.~\ref{fig:neutral}, scenes with fewer achromatic surfaces are more challenging because the estimator relies more heavily on chromatic cues that shift across cameras, where our augmentation provides the largest gains.
{Color reconstruction results on held-out NUS-8 cameras (Fig.~\ref{fig:mapping_cc}) further support this behavior: while diagonal scaling is already relatively accurate on near-neutral patches, our mapping substantially lowers reconstruction error on chromatic patches, reflecting better preservation of cross-camera chromatic cues.}

\vspace{0.4em}
\noindent\textbf{Perturbation Scale}
Table~\ref{tab:ablation-all}(b) evaluates the perturbation scale used in stochastic camera augmentation.
A small perturbation ($\alpha=0.01$) performs best, while deterministic augmentation ($\alpha=0$) and a larger perturbation ($\alpha=0.02$) both give slightly higher errors.
The narrow gap between the two non-zero settings indicates that a moderate perturbation balances camera diversity against realistic color transformations, and that the method is insensitive to this hyperparameter.

\vspace{0.4em}
\noindent\textbf{Target Camera Pool}
Table~\ref{tab:ablation-all}(c) compares two target camera pools for camera augmentation: cameras collected from public Adobe DNG profiles and cameras from the target dataset.
The Adobe camera pool explicitly excludes all cameras appearing in the target dataset.
Despite never observing the target cameras during training, using the {804-camera} Adobe pool {even outperforms augmenting directly toward the target cameras, indicating that broad sensor diversity regularizes better than direct leveraging test sensor information}.
This confirms strong generalization to unseen cameras without target-camera information.

\vspace{0.4em}
\noindent\textbf{Backbone Architecture}
Table~\ref{tab:ablation-all}(d) compares different pretrained backbones for illuminant estimation.
The proposed framework consistently benefits from stronger pretrained visual representations, with DINOv3 ViT-L achieving the best \rev{overall and worst-25\% accuracy} among backbones.

\vspace{0.4em}
\noindent\textbf{Inference Iterations.}
Table~\ref{tab:ablation-all}(e) examines the number of refinement iterations, with the convergence curve plotted in Fig.~\ref{fig:iteration_convergence}.
Using a single iteration leaves a noticeably higher error; error drops rapidly from one to three iterations and plateaus thereafter, so we use three iterations by default.

\vspace{0.4em}
\noindent\textbf{{Input Resolution}}
{Table~\ref{tab:ablation-all}(f) examines the effect of input resolution on Gehler-Shi leave-one-out. Increasing the input from $224{\times}224$ to $448{\times}448$ yields slightly lower worst-case error but offers no overall improvement across the remaining metrics, while quadrupling the number of visual tokens.}

\section{Conclusion {and Limitations}}
We introduced \textbf{CACM}, a camera-agnostic color constancy framework that improves the cross-camera transferability of chromatic-surface cues.
Motivated by an analysis of the image formation model showing that chromatic surfaces are far more affected by camera changes than achromatic ones, CACM learns an illuminant-preserving cross-camera color mapping and uses it for large-scale camera augmentation over a public camera pool, then progressively refines the illuminant estimate at inference so that each prediction is made from an increasingly white-balanced image.
{Across all cross-camera benchmarks, our method achieves state-of-the-art mean and worst-case accuracy without requiring any information from the test camera, while consistently outperforming larger VLM-based models at matched resolution}, and ablations confirm that the color mapping, stochastic augmentation, and iterative refinement each contribute.

\noindent\rev{\textbf{Limitations.} While our method substantially improves cross-camera illuminant estimation, the predicted cross-camera mapping is still not perfectly accurate, as shown in Fig.~\ref{fig:mapping_cc}. Three factors limit its fidelity. First, supervision is restricted to ColorChecker patches from only eight cameras, which limits training diversity. Second, public DNG characterization matrices are not purely physical measurements and often incorporate vendor-specific color rendering preferences. Third, pixel-wise RGB mapping cannot fully resolve metamerism, where different surface spectra yield identical RGB values in one camera but diverge in another. Expanding multi-camera supervision and incorporating spectral or spatially aware cues may address these limits and unlock the full potential of our framework.}

\bibliography{combined_fixed}

\end{document}